\documentclass[11pt,a4paper]{article}

\usepackage[margin=0.9in]{geometry}
\usepackage{microtype}
\usepackage{amsmath,amssymb,amsfonts}
\usepackage{booktabs}
\usepackage{multirow}
\usepackage{graphicx}
\usepackage{xcolor}
\usepackage{enumitem}
\usepackage{caption}
\usepackage{hyperref}
\hypersetup{
  colorlinks=true,
  linkcolor=blue!60!black,
  citecolor=blue!60!black,
  urlcolor=blue!60!black
}

\title{\textbf{KVQSA: Lightweight Query-Selective Attention Heads for Zero-Backbone-Training Local Long-Context LLM Acceleration}}

\author{
  Zixing Wang$^{1,2}$,\quad
  Zhuo Chen$^{3}$,\quad
  Di Chai$^{4}$,\quad
  Leye Wang$^{1*}$ \\[6pt]
  \small $^{1}$Key Laboratory of High Confidence Software Technologies, \\
  \small Ministry of Education, Peking University, Beijing, China \\
  \small $^{2}$Northwestern Polytechnical University, Xi'an, China \quad
  $^{3}$Independent Researcher \\
  \small $^{4}$Shanghai University of Finance and Economics, Shanghai, China \\[4pt]
  \footnotesize $^{*}$Corresponding author \\[4pt]
  \small \texttt{KVMem} Project Technical Report \quad $\cdot$ \quad \url{https://github.com/kvmem/kvqsa}
}

\date{December 2026}

\begin{document}
\maketitle

\begin{abstract}
Long-context inference on consumer and workstation GPUs is fundamentally bottlenecked by KV-cache memory bandwidth during autoregressive decoding. While natively trained sparse attention architectures such as NSA and MoBA achieve strong asymptotic speedups, they require expensive pretraining or continual fine-tuning of base model weights, making them impractical for retrofitting already-released quantized local LLMs. Meanwhile, recent datacenter-oriented distillation methods such as Distilled Latent Sparse Attention (D-LSA) target multi-GPU BF16 serving at 1M--10M scale using hundreds of millions of distillation tokens, leaving single-GPU quantized KV-cache deployment underexplored. We present \textbf{KVQSA}, a general, zero-backbone-training framework for retrofitting lightweight \emph{Query-Selective Attention (QSA)} block-routing heads onto frozen dense and hybrid LLMs for local deployment. KVQSA freezes 100\% of the base model parameters, attaches compact multi-head block-routing projections ($<0.2\%$ parameter overhead; $+106$\,MiB FP16 for a 30B model), and distills them layer-wise via KL divergence against teacher block-attention distributions in \textbf{20.2 seconds} on $8\times$A100 GPUs from 6 unlabeled 8K calibration documents using a $\mathrm{LeakyReLU}\to\mathrm{ReLU}$ annealing schedule that eliminates dead-ReLU collapse. On the systems side, we develop fused $D\in\{128,256\}$ block-sparse CUDA kernels supporting \texttt{FP16}, \texttt{Q8\_0}, and \texttt{Q4\_0} KV caches with Hadamard rotation alignment, $O(1)$ incremental $r=4$ block pooling with 97\% CUDA Graph reuse, and zero-copy PCIe host-memory KV offloading. Evaluated on \texttt{Muse-Glimmer-1.5-30B-UD-IQ4\_XS} (39 sliding-window + 13 global NoPE layers), KVQSA bounds main KV-cache reads to $O(1)$ per decode step with lightweight $O(T/r)$ index scanning, sustaining near-flat decode throughput from 8K to 1M tokens ($49.85\to47.71$\,tok/s), achieving \textbf{5.18$\times$ GPU-KV decode speedup} and \textbf{1.63$\times$ prefill speedup} at 1M context in $24.43$\,GB VRAM, and up to \textbf{48.89$\times$ speedup} under PCIe host-memory KV offloading at 512K. Across \textbf{1,058 paired benchmark questions}---260 long-context questions (\texttt{LongBench-v2}, \texttt{InfiniteBench En.MC}, \texttt{RULER-128K}) and 798 deep-reasoning and coding questions (\texttt{GPQA Diamond}, \texttt{MMLU}, \texttt{LiveCodeBench})---KVQSA maintains overall accuracy closely aligned with dense attention (\textbf{99.3\%--99.5\%} relative retention), with small per-benchmark trade-offs in both directions (ranging from $-3.0$\,pp on ultra-long CoT \texttt{GPQA Diamond} to $+2.0$\,pp on \texttt{LongBench-v2 Code Repo} and \texttt{LiveCodeBench}).
\end{abstract}

\section{Introduction}
\label{sec:intro}

\begin{figure}[!t]
  \centering
  \includegraphics[width=\textwidth]{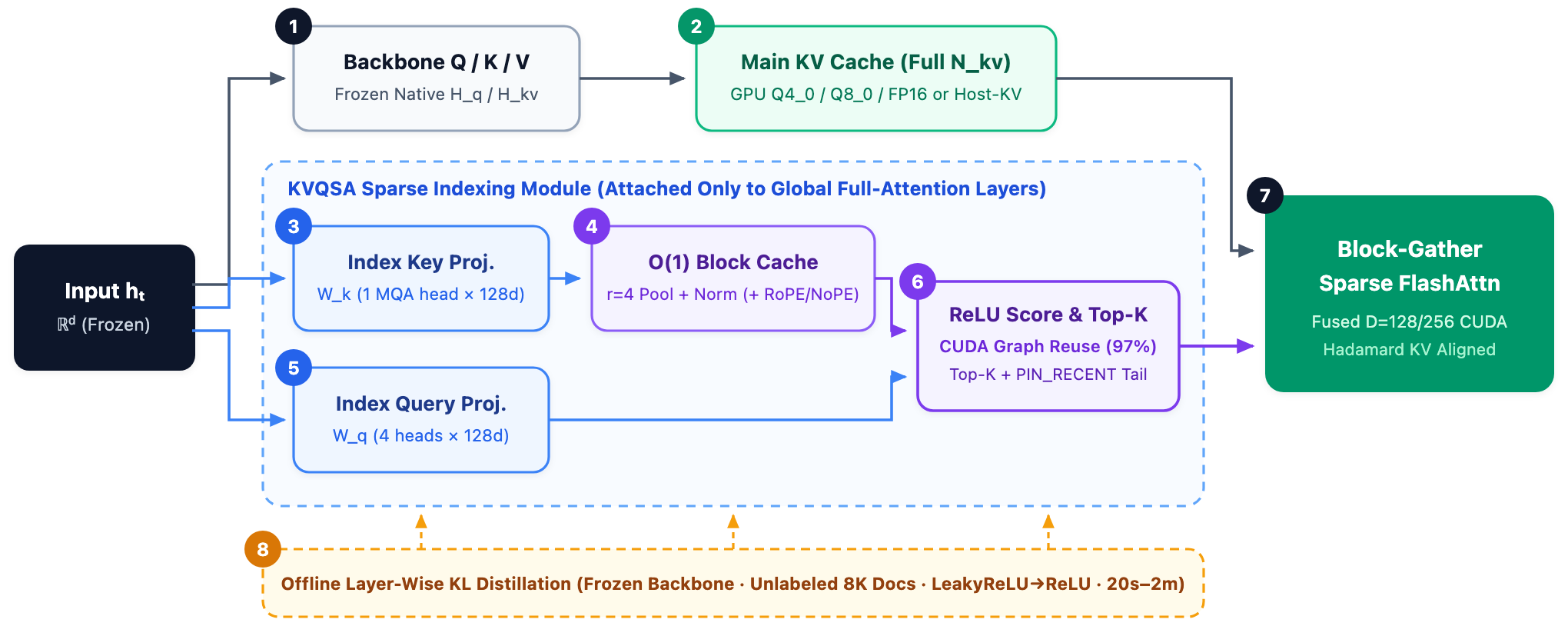}
  \caption{\textbf{Generic KVQSA architecture} (numbered components \textbf{1--8}): \textbf{(1)} Frozen native backbone Q/K/V projections on global full-attention layers only; \textbf{(2)} Full-length main KV cache (\texttt{Q4\_0}/\texttt{Q8\_0}/\texttt{FP16} on GPU or zero-copy PCIe host memory); \textbf{(3)} Single-head MQA index key projection $W_k$ ($1\times 128$d) into an FP16 raw index cache; \textbf{(4)} $O(1)$ incremental $r=4$ mean-pool + RMSNorm + optional RoPE/NoPE into a pooled block cache; \textbf{(5)} Multi-head index query projection $W_q$ ($4\times 128$d); \textbf{(6)} Multi-head ReLU block scoring and Top-$K$ selection (with optional zero-overlap recent-window pinning) achieving 97\% CUDA Graph reuse; \textbf{(7)} Fused $D\in\{128,256\}$ block-gather sparse FlashAttention with Hadamard KV rotation alignment; \textbf{(8)} Offline layer-wise KL distillation on unlabeled 8K documents with 100\% frozen backbone weights.}
  \label{fig:generic_arch}
\end{figure}

Local deployment of 27B--32B open-weight coding and reasoning models on single-GPU workstations (8--24\,GB VRAM) has become a primary workflow for software engineering and agentic assistants. However, as repository-scale coding prompts and deep chain-of-thought (CoT) reasoning traces scale from 32K to 1M tokens, autoregressive decoding enters a severe memory-bandwidth wall: every generated token must stream the entire historical KV cache from GPU HBM (or over PCIe in host-offloaded setups), causing throughput to collapse linearly with context length.

Existing approaches to long-context sparse attention fall into three regimes, each with distinct trade-offs for local deployment:
\begin{enumerate}[leftmargin=1.5em,itemsep=2pt]
  \item \textbf{Natively Trained Sparse Attention} (e.g., NSA~\cite{yuan2025nsa}, MoBA~\cite{lu2025moba}, QSA~\cite{qwen2026qsa}, and N-LSA~\cite{kubicek2026lsa}): Train sparse routing jointly with backbone weights over tens to hundreds of billions of tokens. While effective for newly pretrained models, this paradigm cannot be applied to frozen, already-released quantized GGUF checkpoints without prohibitive compute and risk of altering coding or reasoning behavior.
  \item \textbf{Datacenter-Scale Distilled Sparse Attention} (e.g., D-LSA~\cite{kubicek2026lsa}): Freeze the pretrained backbone and distill lightweight index projections with semantic clustering and hierarchical tree search to overcome quadratic indexing bottlenecks at 1M--10M scale on multi-GPU H200/B300 clusters. However, D-LSA targets BF16 KV caches in server frameworks (SGLang with TP8/CP8) and distills over 352M tokens (48K steps), rather than quantized single-GPU local inference.
  \item \textbf{Heuristic / Training-Free KV Selection} (e.g., StreamingLLM~\cite{xiao2024streamingllm}, Quest~\cite{tang2024quest}): Avoid training entirely by relying on static sinks or min/max key bounding boxes, which degrade on long-range code repository retrieval, Hadamard-rotated quantized KV caches, and deep multi-hop reasoning.
\end{enumerate}

We introduce \textbf{KVQSA}, a practical, efficiency-first retrofitting framework built as a sub-project of \texttt{KVMem}~\cite{chai2026kvmem}. KVQSA treats block-sparse routing as a \emph{lightweight, rapidly distilled sidecar accelerator} that preserves near-lossless dense accuracy while reducing main KV-cache reads per decode step to $O(1)$ (with lightweight $O(T/r)$ block-index scanning). Our main contributions are:
\begin{itemize}[leftmargin=1.5em,itemsep=2pt]
  \item \textbf{Rapid Frozen-Backbone Retrofitting}: Applicable to both RoPE (\texttt{Qwen3.8-27B}) and NoPE (\texttt{Muse-Glimmer-1.5-30B}) global attention layers, distilling all global routing heads in \textbf{20.2 seconds} on $8\times$A100 from 6 unlabeled 8K documents using a $\mathrm{LeakyReLU}\to\mathrm{ReLU}$ annealing schedule that prevents dead-ReLU collapse.
  \item \textbf{Quantized-KV Local Inference Engine}: Fused $D\in\{128,256\}$ block-sparse CUDA kernels in \texttt{llama.cpp}~\cite{gerganov2023llamacpp} supporting \texttt{FP16}, \texttt{Q8\_0}, and \texttt{Q4\_0} KV caches with Hadamard rotation alignment, $O(1)$ incremental $r=4$ block pooling, 31/32 CUDA Graph reuse, shared-memory split-K partitioning, and zero-copy PCIe host-memory KV offloading.
  \item \textbf{Comprehensive 1,058-Question Paired Evaluation \& Cross-Model Generalization}: Dense vs.\ KVQSA validation across 8K--1M speed ladders on both NoPE (\texttt{Muse-Glimmer-1.5-30B}, up to \textbf{5.18$\times$} GPU-KV and \textbf{48.89$\times$} Host-KV) and RoPE (\texttt{Qwen3.8-27B}, up to \textbf{8.97$\times$} GPU-KV) backbones, paired with 260 public long-context questions (\texttt{LongBench-v2}, \texttt{InfiniteBench En.MC}, \texttt{RULER-128K}) and 798 deep-reasoning and competitive coding questions (\texttt{GPQA Diamond}, \texttt{MMLU}, \texttt{LiveCodeBench}).
\end{itemize}

\section{KVQSA Architecture and Retrofitting Playbook}
\label{sec:design}

\subsection{Mathematical Formulation}

For each global full-attention layer $\ell \in \mathcal{G}$ (with pre-attention RMSNorm input $X \in \mathbb{R}^{T \times d_{\text{model}}}$), KVQSA attaches four lightweight routing tensors modeled on QSA~\cite{qwen2026qsa}: query projection $W_q^{(\ell)} \in \mathbb{R}^{d_{\text{model}} \times (H_{\text{idx}} d_{\text{idx}})}$, key projection $W_k^{(\ell)} \in \mathbb{R}^{d_{\text{model}} \times d_{\text{idx}}}$, and two RMSNorm scales $\gamma_q^{(\ell)}, \gamma_k^{(\ell)} \in \mathbb{R}^{d_{\text{idx}}}$ (with $H_{\text{idx}}=4$, $d_{\text{idx}}=128$, compression ratio $r=4$).

\paragraph{Incremental Block Key Cache.}
Raw index keys $k_{\text{raw}}[t] = X[t] W_k^{(\ell)}$ are appended to a dedicated FP16 index key cache. For every block $b \in [\lfloor c_0/r \rfloor, \lfloor (c_0 + n - 1)/r \rfloor]$ touched by a micro-batch starting at slot $c_0$ with $n$ tokens, we compute the mean-pooled, RMS-normalized block key in $O(1)$ work per step:
\begin{equation}
  \bar{k}_b = \operatorname{RMSNorm}\!\left(\frac{1}{r}\sum_{j=0}^{r-1} k_{\text{raw}}[b \cdot r + j];\, \gamma_k^{(\ell)}\right),
\end{equation}
and scatter-write $\bar{k}_b$ into the FP16 pooled block cache. For NoPE global layers (\texttt{Muse-Glimmer}), no RoPE is applied to $q_{\text{idx}}$ or $k_{\text{raw}}$, yielding exact positional invariance from 8K distillation to 1M inference. For RoPE global layers (\texttt{Qwen3.8-27B}), base-layer RoPE is applied prior to pooling and scoring.

\paragraph{Multi-Head ReLU Block Scoring \& Optional Recent-Window Pinning.}
Given multi-head queries $q_{\text{idx}}[t, h] = \operatorname{RMSNorm}( (X[t] W_q^{(\ell)})_h;\, \gamma_q^{(\ell)} )$ for $h \in \{1,\dots,H_{\text{idx}}\}$, the relevance score of historical block $b$ for token position $q = c_0 + i$ is:
\begin{equation}
  S(q, b) = \sum_{h=1}^{H_{\text{idx}}} \operatorname{ReLU}\!\left(\langle q_{\text{idx}}[q, h],\, \bar{k}_b \rangle\right) + M_{\text{vis}}(q, b).
\end{equation}
Let $\text{own} = \lfloor q/r \rfloor$ and $n_{\text{sel}} = K_{\text{tok}}/r$, where $K_{\text{tok}}$ is the sparse historical token budget. Our runtime also supports an optional zero-overlap recent-window pinning parameter $P_{\text{recent}}$ ($n_{\text{pin}} = P_{\text{recent}}/r$, default $P_{\text{recent}}=0$ in all reported benchmarks): defining $\text{pin}_0 = \text{own} - n_{\text{pin}}$, the causal visibility mask $M_{\text{vis}}(q,b)$ equals $0$ for $b < \text{pin}_0$ and $-\infty$ otherwise. Top-$n_{\text{sel}}$ blocks are selected strictly from $\{0,\dots,\text{pin}_0 - 1\}$ and concatenated with the contiguous tail blocks:
\begin{equation}
  \mathcal{B}(q) = \operatorname{TopK}_{n_{\text{sel}}}\!\left(S(q, 0:\text{pin}_0)\right) \;\cup\; \{\text{pin}_0, \text{pin}_0 + 1, \dots, \text{own}\},
\end{equation}
with intra-block causal masking applied to the final $\text{own}$ block ($1 \le \text{rem} = (q \bmod r) + 1 \le r$). By construction, historical Top-$K$ and pinned recent blocks have strictly zero overlap, and the fused sparse kernel executes with fixed tensor shapes preserving 31/32 CUDA Graph reuse.

\begin{figure}[htbp]
  \centering
  \includegraphics[width=\textwidth]{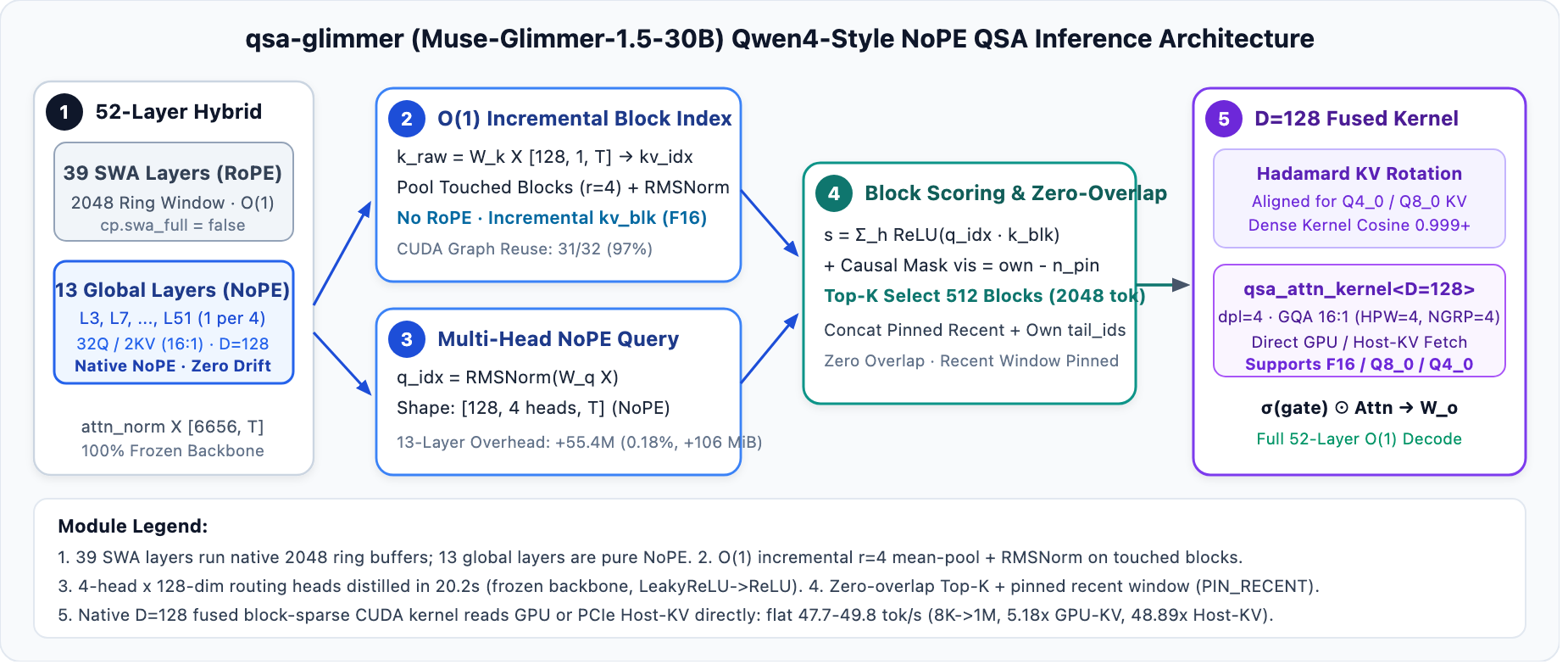}
  \caption{Concrete instantiation of \textbf{KVQSA} on \texttt{Muse-Glimmer-1.5-30B}: 39 SWA layers operate with bounded $O(1)$ 2048-token sliding-window ring buffers, while the 13 global NoPE layers execute $O(1)$ incremental $r=4$ block pooling, Top-$K$ block selection, Hadamard-aligned KV rotation, and fused $D=128$ block-sparse FlashAttention.}
  \label{fig:arch}
\end{figure}

\subsection{Anti-Dead-ReLU Distillation Schedule}

For each global layer independently, we minimize the forward KL divergence between teacher block-aggregated attention probabilities $p_{\text{tgt}}(q, b)$ and the softmax of predicted scores $\operatorname{softmax}(S(q, b)/\tau)$ over 6 diverse 8,192-token calibration documents covering prose, technical documentation, multi-file code repositories, and single-file source code ($\sim$48K tokens total).

\paragraph{Why 48K Calibration Tokens Generalize to 160K--1M.}
Although 6 documents of 8K tokens represent a small text footprint, each layer receives dense pairwise KL supervision over every causal query--block pair $(q, b)$ in the sequence (approximately $8{,}192 \times 1{,}024 \approx 8.4\text{M}$ query--block pairs per document, or $\sim$50M supervision pairs per layer across 6 documents). Moreover, on NoPE global layers (\texttt{Muse-Glimmer}), both queries and keys are strictly position-invariant, so a content-matching routing subspace learned at 8K transfers directly to 128K--1M without positional distribution shift.

\paragraph{Preventing Middle-Layer Dead-ReLU Collapse.}
A key empirical finding is that training with hard $\operatorname{ReLU}$ from step 0 at $\text{lr}=3\times10^{-3}$ causes dead-ReLU collapse on sensitive middle layers (Table~\ref{tab:distill_ablation}): Layers 11 and 15 in \texttt{Muse-Glimmer} stall at held-out top-512 attention mass recall of $49\%\text{--}62\%$. Switching to $\text{lr}=1.5\times10^{-3}$ with a 150-step linear warmup and a \textbf{300-step linear annealing schedule from $\operatorname{LeakyReLU}(0.05)$ to $\operatorname{ReLU}$} eliminates collapse completely, raising Layers 11 and 15 to $89.6\%$ and $88.6\%$ ($\text{mean}=89.01\%$ across all 13 global layers in \textbf{20.2 seconds} on $8\times$A100).

\begin{table}[htbp]
\centering
\caption{Effect of $\mathrm{LeakyReLU}(0.05)\to\mathrm{ReLU}$ annealing during frozen-backbone distillation on \texttt{Muse-Glimmer-1.5-30B} (held-out top-512 attention mass recall across the 13 global layers, $8\times$A100).}
\label{tab:distill_ablation}
\small
\resizebox{\textwidth}{!}{%
\begin{tabular}{@{}lcccc@{}}
\toprule
\textbf{Distillation Schedule} & \textbf{Layer 11 Recall} & \textbf{Layer 15 Recall} & \textbf{13-Layer Mean} & \textbf{Wall Time} \\
\midrule
Hard ReLU from step 0 ($\text{lr}=3\times10^{-3}$) & 49\%--62\% (collapsed) & 49\%--62\% (collapsed) & $<80\%$ & $\sim$20\,s \\
$\mathrm{LeakyReLU}(0.05)\to\mathrm{ReLU}$ ($\text{lr}=1.5\times10^{-3}$) & \textbf{89.6\%} & \textbf{88.6\%} & \textbf{89.01\%} & \textbf{20.2\,s} \\
\bottomrule
\end{tabular}%
}
\end{table}

\subsection{Standard 5-Step Onboarding Playbook for New Models}
\begin{enumerate}[leftmargin=1.5em,itemsep=2pt]
  \item \textbf{Architecture Audit}: Identify global vs.\ local (SWA, GDN, or Mamba) layers, positional encoding scheme (NoPE vs.\ RoPE), head dimension $D$, GQA ratio, and quantized KV Hadamard rotation requirements.
  \item \textbf{Teacher Attention Capture}: Extract pre-attention normalized hidden states and teacher block-attention distributions over 6--8 diverse 8K calibration documents ($\sim$40\,s on $1\times$A100).
  \item \textbf{Parallel Layer Distillation}: Distill all global routing heads in parallel with $\mathrm{LeakyReLU}\to\mathrm{ReLU}$ annealing, enforcing held-out top-512 attention mass recall $\ge 85\%$ on every global layer.
  \item \textbf{Full-Block Kernel Equivalence Gate}: Verify the fused sparse CUDA kernel with 100\% causal block coverage across \texttt{FP16}, \texttt{Q8\_0}, and \texttt{Q4\_0} KV caches, requiring zero NaNs, logits cosine similarity $\ge 0.9985$, and exact next-token Argmax agreement.
  \item \textbf{Sidecar Weight Packing \& Deployment}: Pack the FP16 routing projections and FP32 norm weights directly into any quantized GGUF model checkpoint (deploying with e.g.\ $K_{\text{tok}}=2048$ or $4096$).
\end{enumerate}

\section{Systems and CUDA Kernel Engineering}
\label{sec:systems}

We integrate KVQSA natively into the \texttt{KVMem}/\texttt{llama.cpp}~\cite{gerganov2023llamacpp,chai2026kvmem} runtime with four systems optimizations tailored to local GPU deployment (implementation and build utilities are released in our public repository):
\begin{itemize}[leftmargin=1.5em,itemsep=2pt]
  \item \textbf{Templated $D\in\{128,256\}$ Fused Block-Sparse Kernels}: We instantiate warp-specialized block-gather FlashAttention and split-K combine kernels supporting \texttt{FP16}, \texttt{Q8\_0}, and \texttt{Q4\_0} KV caches for both $D=256$ (\texttt{Qwen3.8-27B}) and $D=128$ on $16:1$ GQA (\texttt{Muse-Glimmer-1.5-30B}), applying Hadamard rotation transformations consistently around sparse attention whenever quantized KV is enabled.
  \item \textbf{Multi-Quant Shared-Memory Split-K Guard}: During 512-token prefill with large working block counts (e.g., when optional recent-window pinning $P_{\text{recent}}=12288$ raises the working set to $3{,}648$ blocks), dynamic shared memory per thread block reaches $72{,}960$\,B ($>48$\,KB hardware limit) without split-K partitioning. Enforcing automatic split-K partitioning whenever the working block count exceeds 1,024 across all KV cache precisions (\texttt{FP16}, \texttt{Q8\_0}, and \texttt{Q4\_0}) bounds per-CTA shared memory to $\le 2.5$\,KB.
  \item \textbf{Hybrid Dual Index Cache \& Host-KV Offloading}: Within the interleaved sliding-window attention (iSWA) cache manager, we mount the compact raw and pooled index caches directly on GPU (requiring $<1\%$ of main KV memory) while allowing full-length main KV caches to reside either on GPU or in zero-copy pinned host RAM accessed selectively over PCIe.
  \item \textbf{512K--1M Graph Sizing \& Chunked Index Scoring}: We expand compute-graph node capacity for 52--65 layer hybrid models and tile index query--block scoring chunks to $\le 256$\,MiB temporary memory, enabling single-GPU execution up to 1M tokens.
\end{itemize}

\begin{table}[h]
\centering
\caption{Full-block CUDA kernel equivalence verification against dense FlashAttention (1,028 tokens, 100\% causal coverage, $202{,}048$-token vocabulary).}
\label{tab:kernel_verify}
\small
\begin{tabular}{@{}lcccc@{}}
\toprule
\textbf{KV Cache Precision} & \textbf{NaN Count} & \textbf{Logits RMSE} & \textbf{Cosine Sim.} & \textbf{Argmax Match} \\
\midrule
\texttt{FP16} & 0 & 0.186 & \textbf{0.99995} & Exact \\
\texttt{Q8\_0} (w/ Hadamard) & 0 & 0.527 & \textbf{0.99920} & Exact \\
\texttt{Q4\_0} (w/ Hadamard) & 0 & 1.194 & \textbf{0.99869} & Exact \\
\bottomrule
\end{tabular}
\end{table}

\section{Experimental Evaluation}
\label{sec:experiments}

All paired evaluations use strictly identical settings for dense attention and KVQSA: native chat templates, \texttt{Q4\_0} quantized KV cache, bounded sliding-window caches for SWA layers, FlashAttention~\cite{dao2022flashattention}, $P_{\text{recent}}=0$, and greedy decoding.

\subsection{Speed and VRAM Scaling (8K \texorpdfstring{$\to$}{to} 1M GPU-KV and Low-VRAM Host-KV)}

\begin{figure}[t]
  \centering
  \includegraphics[width=\textwidth]{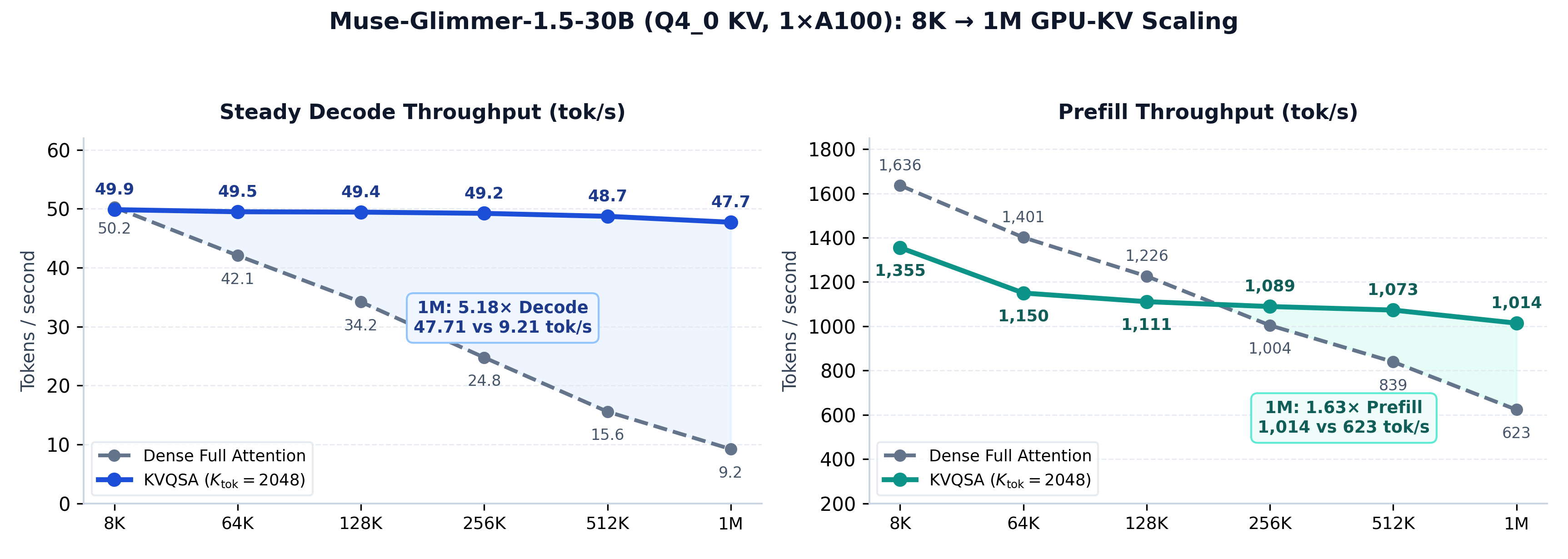}
  \caption{GPU-KV (\texttt{Q4\_0}) decode and prefill scaling from 8K to 1M tokens on a single A100 (matching Table~\ref{tab:speed_ladder}).}
  \label{fig:speed_ladder}
\end{figure}

\begin{figure}[t]
  \centering
  \includegraphics[width=\textwidth]{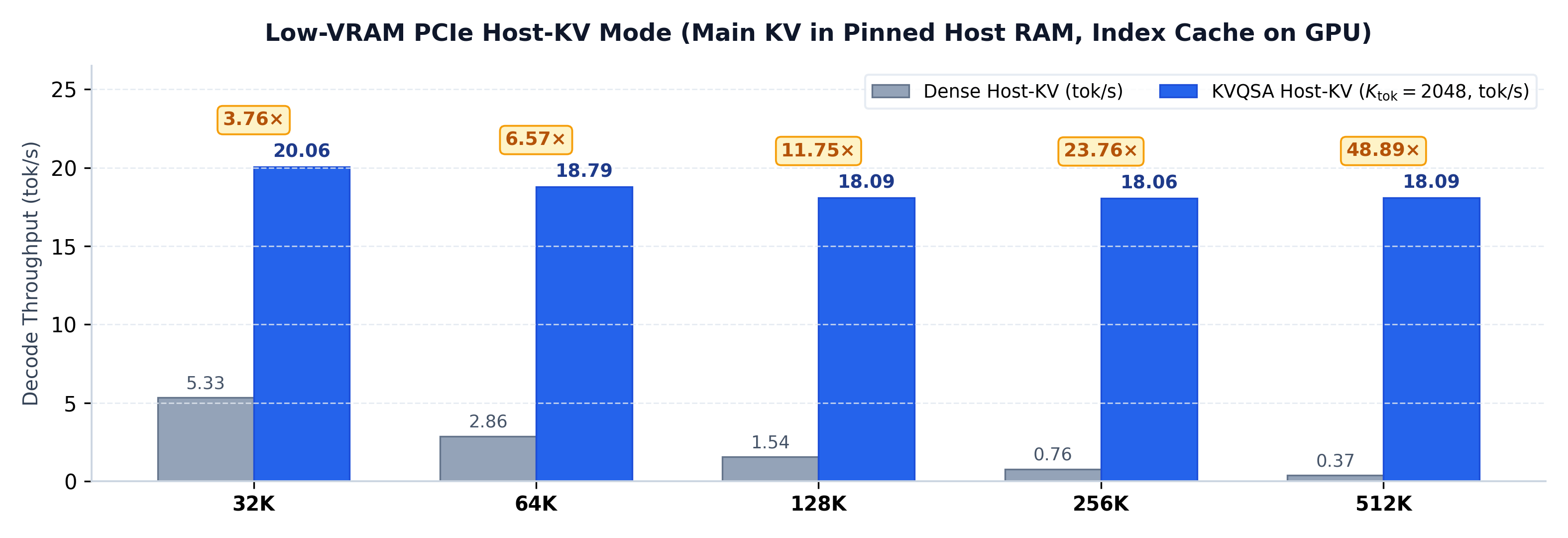}
  \caption{Low-VRAM PCIe host-memory KV decode scaling (32K$\to$512K), reaching \textbf{48.89$\times$} speedup at 512K (matching Table~\ref{tab:speed_ladder}).}
  \label{fig:hostkv}
\end{figure}

Table~\ref{tab:speed_ladder} and Figures~\ref{fig:speed_ladder}--\ref{fig:hostkv} report single-A100 (80\,GB) throughput on \texttt{Muse-Glimmer-1.5-30B-UD-IQ4\_XS}. In GPU-KV (\texttt{Q4\_0}) mode, KVQSA maintains near-flat decode throughput ($49.85\to47.71$\,tok/s across 128$\times$ context growth), achieving \textbf{5.18$\times$ decode speedup} and \textbf{1.63$\times$ prefill speedup} at 1M tokens in \textbf{24.43\,GB VRAM}. Under PCIe host-memory KV offloading (simulating 8--16\,GB consumer GPUs), dense decoding collapses to $0.37$\,tok/s at 512K while KVQSA sustains $18.09$\,tok/s (\textbf{48.89$\times$ speedup}). Doubling the sparse budget $K_{\text{tok}}$ from $2048\to4096$ costs only $1.5\%$ decode speed ($49.22\to48.45$\,tok/s at 256K).

\begin{table}[htbp]
\centering
\caption{Speed and VRAM scaling on \texttt{Muse-Glimmer-1.5-30B-UD-IQ4\_XS} ($1\times$A100, \texttt{Q4\_0} KV, bounded SWA window, $K_{\text{tok}}=2048$).}
\label{tab:speed_ladder}
\resizebox{\textwidth}{!}{%
\begin{tabular}{@{}lccccccc@{}}
\toprule
\textbf{Context} & \textbf{Dense Dec.} & \textbf{KVQSA Dec.} & \textbf{Dec.\ Speedup} & \textbf{Dense Pref.} & \textbf{KVQSA Pref.} & \textbf{Pref.\ Speedup} & \textbf{KVQSA VRAM} \\
\midrule
8K & 50.25 t/s & 49.85 t/s & 0.99$\times$ & 1,636 t/s & 1,355 t/s & 0.83$\times$ & 15.79 GB \\
64K & 42.06 t/s & 49.49 t/s & 1.18$\times$ & 1,401 t/s & 1,150 t/s & 0.82$\times$ & 16.43 GB \\
128K & 34.18 t/s & 49.43 t/s & 1.45$\times$ & 1,226 t/s & 1,111 t/s & 0.91$\times$ & 17.07 GB \\
256K & 24.75 t/s & 49.22 t/s & 1.99$\times$ & 1,004 t/s & 1,089 t/s & 1.08$\times$ & 18.35 GB \\
\textbf{512K} & 15.56 t/s & \textbf{48.72 t/s} & \textbf{3.13$\times$} & 839 t/s & \textbf{1,073 t/s} & \textbf{1.28$\times$} & \textbf{20.48 GB} \\
\textbf{1M (1,048K)} & 9.21 t/s & \textbf{47.71 t/s} & \textbf{5.18$\times$} & 623 t/s & \textbf{1,014 t/s} & \textbf{1.63$\times$} & \textbf{24.43 GB} \\
\midrule
\multicolumn{8}{@{}l}{\emph{Low-VRAM Host-KV Mode (Zero-Copy Pinned Host RAM for Main KV; GPU-Resident Index Cache)}} \\
32K / 64K / 128K & 5.33 / 2.86 / 1.54 & \textbf{20.06 / 18.79 / 18.09} & \textbf{3.76$\times$ / 6.57$\times$ / 11.75$\times$} & \multicolumn{4}{c}{Main KV in host RAM; index cache on GPU} \\
\textbf{256K / 512K} & 0.76 / 0.37 t/s & \textbf{18.06 / 18.09 t/s} & \textbf{23.76$\times$ / 48.89$\times$} & \multicolumn{4}{c}{1.25$\times$ prefill speedup at 512K} \\
\bottomrule
\end{tabular}%
}
\end{table}

\subsection{Authoritative Public Long-Context Benchmarks (260 Paired Questions)}

\begin{figure}[t]
  \centering
  \includegraphics[width=\textwidth]{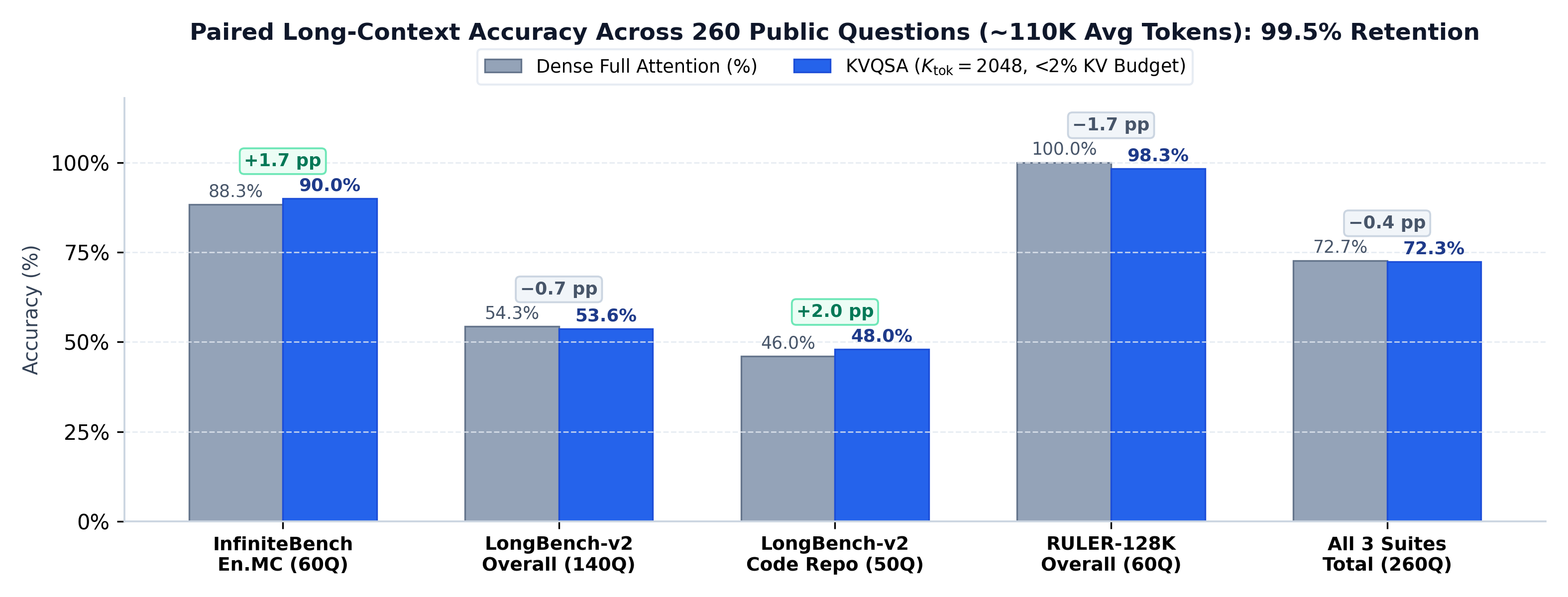}
  \caption{Paired Dense vs.\ KVQSA accuracy across 260 public long-context benchmark questions (matching Table~\ref{tab:long_ctx}).}
  \label{fig:auth260}
\end{figure}

We evaluate on three public long-context benchmarks averaging $\sim$110K tokens per prompt: \texttt{LongBench-v2}~\cite{bai2024longbenchv2} (140Q across all 6 domains, including all 50 Code Repository Understanding questions averaging 160K tokens), \texttt{InfiniteBench En.MC}~\cite{zhang2024infinitebench} (60Q, 122K avg), and \texttt{RULER-128K}~\cite{hsieh2024ruler} (60Q across 4 canonical tasks). As shown in Table~\ref{tab:long_ctx} and Figure~\ref{fig:auth260}, KVQSA ($K_{\text{tok}}=2048$, $<2\%$ KV budget) achieves \textbf{72.3\% (188/260)} vs.\ Dense \textbf{72.7\% (189/260)} (\textbf{99.5\% retention}), matching dense quality closely overall with modest bidirectional variations across subsets ($+1.7$\,pp on \texttt{InfiniteBench En.MC}, $+2.0$\,pp on \texttt{LongBench-v2 Code Repository Understanding}, $-0.7$\,pp on overall \texttt{LongBench-v2}, and $-1.7$\,pp on \texttt{RULER-128K}).

\begin{table}[htbp]
\centering
\caption{Paired accuracy on 260 public long-context questions ($\sim$110K avg tokens, $K_{\text{tok}}=2048$).}
\label{tab:long_ctx}
\resizebox{\textwidth}{!}{%
\begin{tabular}{@{}lccccc@{}}
\toprule
\textbf{Benchmark} & \textbf{Items} & \textbf{Avg.\ Tok} & \textbf{Dense} & \textbf{KVQSA ($K_{\text{tok}}=2048$)} & \textbf{$\Delta$} \\
\midrule
LongBench-v2 (6 Domains) & 140 & 106K & 54.3\% (76/140) & 53.6\% (75/140) & $-0.7$\,pp \\
\quad $\hookrightarrow$ Code Repository Understanding & 50 & 160K & 46.0\% (23/50) & 48.0\% (24/50) & $+2.0$\,pp \\
InfiniteBench En.MC & 60 & 122K & 88.3\% (53/60) & 90.0\% (54/60) & $+1.7$\,pp \\
RULER-128K & 60 & 108K & 100.0\% (60/60) & 98.3\% (59/60) & $-1.7$\,pp \\
\midrule
\textbf{260Q Overall Total} & \textbf{260} & \textbf{$\sim$110K} & \textbf{72.7\% (189/260)} & \textbf{72.3\% (188/260)} & \textbf{$-0.4$\,pp} \\
\bottomrule
\end{tabular}%
}
\end{table}

\subsection{798-Question Deep Reasoning and Competitive Coding Suite}

To stress-test KVQSA on long self-generated chain-of-thought reasoning (up to 32K output tokens), we evaluate a 798-question reasoning suite under \texttt{Muse-Glimmer-1.5}'s maximum reasoning effort setting (fixed random seed): \texttt{GPQA Diamond}~\cite{rein2024gpqa} (all 198Q), \texttt{MMLU}~\cite{hendrycks2021mmlu} (500Q stratified across all 57 subjects), and \texttt{LiveCodeBench}~\cite{jain2024livecodebench} (100Q graded via official public and private unit tests in isolated Python sandboxes).

\begin{table}[htbp]
\centering
\caption{Paired evaluation on the 798-question deep reasoning suite (\texttt{Q4\_0} KV, $K_{\text{tok}}=4096$, $P_{\text{recent}}=0$).}
\label{tab:reasoning_798}
\resizebox{\textwidth}{!}{%
\begin{tabular}{@{}lccccc@{}}
\toprule
\textbf{Benchmark} & \textbf{Items} & \textbf{Dense} & \textbf{KVQSA ($K_{\text{tok}}=4096$)} & \textbf{$\Delta$ (Win / Loss)} & \textbf{P50 / P90 Gen Tok} \\
\midrule
GPQA Diamond (full) & 198 & 90.91\% (180/198) & 87.88\% (174/198) & $-3.03$\,pp ($+0/-6$) & 3,562 / 17.4K--19.1K \\
MMLU (57 subjects) & 500 & 92.80\% (464/500) & 92.60\% (463/500) & $-0.20$\,pp ($+0/-1$) & 774 / 2,326 \\
LiveCodeBench (sandbox) & 100 & 81.00\% (81/100) & 83.00\% (83/100) & $+2.00$\,pp ($+2/-0$) & 6,946--7,504 / 32,768 \\
\midrule
\textbf{3-Suite Macro Avg.} & \textbf{798} & \textbf{88.24\%} & \textbf{87.83\%} & \textbf{$-0.41$\,pp} & --- \\
\textbf{798Q Micro Total} & \textbf{798} & \textbf{90.85\% (725/798)} & \textbf{90.23\% (720/798)} & \textbf{$-0.63$\,pp (99.3\%)} & --- \\
\bottomrule
\end{tabular}%
}
\end{table}

Overall, Table~\ref{tab:reasoning_798} shows that KVQSA remains closely aligned with dense attention across the 798-question suite (99.3\% micro retention, $-0.41$\,pp macro average), with small per-suite trade-offs: \texttt{MMLU} (500Q) matches dense attention on 499/500 questions ($-0.20$\,pp), \texttt{LiveCodeBench} (100Q) shifts by $+2.00$\,pp ($+2/-0$), and \texttt{GPQA Diamond} shows a $-3.03$\,pp ($+0/-6$) gap occurring exclusively on ultra-long CoT traces ($P90=19\text{K}$ tokens) run with $P_{\text{recent}}=0$.

\subsection{Cross-Model Efficiency Generalization (\texttt{Qwen3.8-27B} RoPE Backbone)}

To verify hardware-efficiency generality beyond NoPE hybrid architectures, we applied the identical KVQSA pipeline (Figure~\ref{fig:generic_arch}) to \texttt{Qwen3.8-27B-UD-IQ4\_XS} (65 layers: 49 GDN linear layers + 16 global RoPE full-attention layers, $d_{\text{model}}=5120$, $D=256$; $+52.4\text{M}$ params / $0.19\%$, distilled in 128.6\,s / $1.64$\,GiB VRAM with mean top-512 attention mass recall of $90.76\%$). Table~\ref{tab:qwen27b} summarizes its end-to-end GPU-KV and $\le 8.4$\,GiB low-VRAM host-KV speed scaling: KVQSA sustains $50.23\to46.53$\,tok/s across 8K--1M tokens, delivering up to \textbf{8.97$\times$} GPU-KV decode speedup at 1M and \textbf{7.23$\times$} at 128K under low-VRAM host offloading.

\begin{table}[htbp]
\centering
\caption{Cross-model efficiency generalization on \texttt{Qwen3.8-27B-UD-IQ4\_XS} (16 global RoPE layers, $D=256$, \texttt{Q4\_0} KV, $1\times$A100).}
\label{tab:qwen27b}
\resizebox{\textwidth}{!}{%
\begin{tabular}{@{}lcccc@{}}
\toprule
\textbf{Evaluation Regime} & \textbf{Context} & \textbf{Dense Baseline} & \textbf{KVQSA (\texttt{Qwen3.8-27B})} & \textbf{Speedup} \\
\midrule
\multicolumn{5}{@{}l}{\emph{GPU-KV Speed Ladder (Prefill / Steady Decode, \texttt{Q4\_0} KV)}} \\
8K / 16K GPU-KV & 8K / 16K & 50.89 / 45.90 t/s & 50.23 / 50.17 t/s & 0.99$\times$ / 1.09$\times$ \\
64K GPU-KV & 64K & 848.7 / 32.07 t/s & \textbf{928.0 / 49.71 t/s} & \textbf{1.09$\times$ / 1.55$\times$} \\
128K GPU-KV & 128K & 652.2 / 22.49 t/s & \textbf{910.5 / 49.02 t/s} & \textbf{1.40$\times$ / 2.18$\times$} \\
256K GPU-KV & 256K & 428.4 / 13.29 t/s & \textbf{886.8 / 48.55 t/s} & \textbf{2.07$\times$ / 3.65$\times$} \\
512K GPU-KV & 512K & 274.8 / 7.91 t/s & \textbf{853.6 / 48.78 t/s} & \textbf{3.11$\times$ / 6.17$\times$} \\
\textbf{1,024K (1M) GPU-KV} & \textbf{1M} & 339.3 / 5.19 t/s & \textbf{771.7 / 46.53 t/s} & \textbf{2.27$\times$ / 8.97$\times$} \\
\midrule
\multicolumn{5}{@{}l}{\emph{$\le 8.4$\,GiB Low-VRAM Mode (Host-Memory KV Cache, 52 CPU-Offloaded FFN Layers)}} \\
32K / 64K / \textbf{128K} ($\le 8.4$\,GiB) & Host-KV & 1.75 / 1.12 / 0.62 t/s & \textbf{4.65 / 4.19 / 4.48 t/s} & \textbf{2.66$\times$ / 3.74$\times$ / 7.23$\times$} \\
\bottomrule
\end{tabular}%
}
\end{table}

\section{Related Work and Comparison with Latent Sparse Attention}
\label{sec:comparison}

KVQSA builds upon the $r=4$ block-pooled indexing geometry of Query-Selective Attention (QSA)~\cite{qwen2026qsa} and shares the frozen-backbone distillation philosophy of Distilled Latent Sparse Attention (D-LSA)~\cite{kubicek2026lsa}, while targeting a complementary systems regime: single-GPU consumer workstations with quantized model weights, quantized KV caches, and host-memory offloading. Table~\ref{tab:lsa_comparison} summarizes the technical differences across representative sparse attention methods.

\begin{table}[htbp]
\centering
\caption{Technical comparison of \textbf{KVQSA} against training-free sparse attention (StreamingLLM~\cite{xiao2024streamingllm}, Quest~\cite{tang2024quest}), natively trained sparse attention (NSA~\cite{yuan2025nsa}, MoBA~\cite{lu2025moba}), and Latent Sparse Attention (D-LSA / N-LSA~\cite{kubicek2026lsa}).}
\label{tab:lsa_comparison}
\resizebox{\textwidth}{!}{%
\begin{tabular}{@{}llllll@{}}
\toprule
\textbf{Dimension} & \textbf{StreamingLLM} & \textbf{Quest} & \textbf{NSA / MoBA} & \textbf{LSA (D-LSA / N-LSA)} & \textbf{KVQSA (Ours)} \\
\midrule
Backbone Weights & Frozen & Frozen & Full / Cont.\ Train & Frozen (D-LSA) / Native (N-LSA) & \textbf{100\% Frozen} \\
Distill / Train Cost & None & None & 10B--100B+ tokens & 352M tok / 48K steps (D-LSA) & \textbf{48K tok / 20.2\,s ($8\times$A100)} \\
Param Overhead & $0\%$ & $0\%$ & Native arch & Small index proj.\ ($d=64$) & \textbf{$0.18\%$ ($+106$\,MiB FP16)} \\
Indexing Unit & Token sink & Page (16--64) & 64--512 tok blocks & Semantic Ward buckets (Flat/Tree) & \textbf{$r=4$ sequential mean-pool} \\
Indexer Scaling & $O(1)$ & $O(T/B)$ & $O(T/B)$ & $O(T/\bar{n}_b)$ Flat; $O(\log T)$ Tree & \textbf{$O(T/4)$ flat; $O(1)$ main KV} \\
Positional Handling & Sink + window & Per-page bbox & Native & RoPE-free slice / NoPE & \textbf{Native RoPE or NoPE} \\
Target KV Precision & FP16/BF16 & FP16/BF16 & FP16/BF16 & BF16 (H200 / B300) & \textbf{FP16 / Q8\_0 / Q4\_0 (Hadamard)} \\
Target Serving Regime & Single GPU & Single GPU & Datacenter GPU & Multi-GPU SGLang (TP8/CP8) & \textbf{Local GPU + PCIe Host-KV} \\
\bottomrule
\end{tabular}%
}
\end{table}

\paragraph{Key Complementary Differences from Latent Sparse Attention (LSA).}
\begin{enumerate}[leftmargin=1.5em,itemsep=2pt]
  \item \textbf{Ultra-Long Datacenter Indexing vs.\ Local Quantized Bandwidth}: LSA~\cite{kubicek2026lsa} addresses the regime from 1M to 10M tokens on multi-GPU Hopper/Blackwell nodes (8$\times$H200/B300), where flat indexer scanning becomes the primary prefill bottleneck (up to 98\% of layer time at 10M). It therefore introduces online Ward semantic clustering and hierarchical tree search to achieve $O(T\log T)$ subquadratic prefill. By contrast, KVQSA targets 8K--1M local inference on single 8--24\,GB consumer GPUs, where the dominant bottleneck is main KV-cache HBM/PCIe bandwidth rather than indexer compute; flat $r=4$ block indexing incurs negligible overhead up to 1M tokens while avoiding clustering latency and dynamic bucket tables.
  \item \textbf{20-Second Calibration Distillation vs.\ 352M-Token Distillation}: While D-LSA freezes the backbone and distills index projections over 352M tokens (16K--1M sequences across 48K steps) to preserve clustering fidelity up to 10M tokens, KVQSA distills per-layer QSA routing heads on 6--8 diverse 8K calibration documents ($\sim$48K--64K tokens) in \textbf{20.2 seconds} on $8\times$A100 using $\mathrm{LeakyReLU}(0.05)\to\mathrm{ReLU}$ annealing. Because the backbone remains 100\% frozen, a single $+106$\,MiB FP16 sidecar attaches directly to any quantization level (\texttt{IQ4\_XS}, \texttt{Q4\_K\_M}, \texttt{Q8\_0}, \texttt{FP16}).
  \item \textbf{Hadamard-Rotated Quantized KV Compatibility}: D-LSA operates on BF16 KV caches via SGLang and FlashAttention-3/TRT-LLM kernels. In contrast, local \texttt{llama.cpp} deployments rely heavily on \texttt{Q4\_0} and \texttt{Q8\_0} quantized KV caches with orthogonal Hadamard rotations. KVQSA aligns Hadamard rotations directly around its fused block-sparse CUDA kernels, achieving \texttt{Q4\_0} full-block cosine similarity of \textbf{0.99869} with exact next-token agreement.
  \item \textbf{Zero-Copy PCIe Host-KV Offloading}: Where datacenter systems rely on 8-GPU context parallelism (CP8) to hold long KV caches in HBM, KVQSA decouples the tiny GPU-resident index caches from a pinned host-memory main KV cache, allowing single 8--16\,GB GPUs to read only the selected Top-$K$ blocks over PCIe (up to \textbf{48.89$\times$} decode speedup at 512K).
  \item \textbf{Hybrid SWA/GDN + NoPE/RoPE Synergy}: Like LSA's evaluation on hybrid GDN/global models, KVQSA attaches strictly to global full-attention layers while enforcing bounded native sliding-window ring buffers on SWA layers. On 3:1 hybrid models such as \texttt{Muse-Glimmer-1.5-30B}, this restricts index memory strictly to the 13 global layers (reducing index footprint by 60\% compared to indexing all layers) and keeps total per-step KV reads bounded across all 52 layers.
\end{enumerate}

\section{Engineering Lessons, Limitations, and Conclusion}
\label{sec:conclusion}

Our experiments highlight three practical lessons for local sparse attention systems: (1) hybrid SWA+NoPE models require bounded native sliding-window ring buffers to keep memory and compute bounded across all layers; (2) quantized KV caches require explicit Hadamard rotation alignment around sparse kernels; and (3) $\mathrm{LeakyReLU}\to\mathrm{ReLU}$ annealing is essential to prevent middle-layer dead-ReLU collapse during rapid frozen-backbone distillation.

\paragraph{Limitations and Future Work.}
First, all reported benchmarks were evaluated with $P_{\text{recent}}=0$, where \texttt{GPQA Diamond} showed a $-3.03$\,pp gap on 19K-token CoT traces; directly quantifying the accuracy and throughput trade-off of nonzero $P_{\text{recent}}$ on ultra-long CoT and strict-schema agentic tool-calling workloads (including incorporating realistic agent workflow trajectories into distillation calibration data) is an immediate next step. Second, our cross-model evaluation on \texttt{Qwen3.8-27B} (RoPE) validates distillation recall ($90.76\%$) and end-to-end efficiency (up to $8.97\times$), while full end-to-end task accuracy benchmarks on RoPE backbones are planned for the next revision. Third, while flat $r=4$ block indexing is negligible up to 1M tokens, scaling to multi-million-token workspaces will benefit from combining KVQSA with hierarchical indexing (as in LSA~\cite{kubicek2026lsa}), tiered host/NVMe workspace virtualization and prefetching in \texttt{KVMem}~\cite{chai2026kvmem}, and sub-4-bit KV quantization. All code, distillation pipelines, and model-packing utilities are released in the open-source \texttt{kvqsa} repository.

\bibliographystyle{plain}
\bibliography{references}

\end{document}